\documentclass[11pt]{article}
\usepackage[T1]{fontenc}
\usepackage[utf8]{inputenc}
\usepackage{newtxtext,newtxmath}
\usepackage[a4paper,margin=2.5cm]{geometry}
\usepackage{graphicx}
\usepackage{booktabs,tabularx,array}
\usepackage[labelfont=bf,font=small]{caption}
\usepackage{authblk}
\usepackage{xcolor}
\usepackage{xurl}
\usepackage[hidelinks]{hyperref}
\usepackage{setspace}
\newenvironment{tablenotes}{\par\vspace{2pt}\footnotesize\raggedright\renewcommand{\item}[1][]{}}{\par}

\title{Weighing the scales: Language models as judges of regulatory impact assessments}
\author[1,2]{Maxwell Wegelin Sarmento de Carvalho}
\author[3]{Flavio Saab}
\author[4]{Luiz Felipe Monteiro Seixas}
\author[3]{Henrique Cavalieri da Silva}
\author[3]{Marne Santos de Melo}
\affil[1]{Superintendency for Tariff Management and Economic Regulation (STR), National Electricity Agency (ANEEL), Bras\'ilia, Brazil}
\affil[2]{Professional Master's Program in Law, Regulation and Public Policy, Faculty of Law, University of Bras\'ilia (UnB), Bras\'ilia, Brazil}
\affil[3]{Department of Regulatory Policy, Secretariat for Competitiveness and Regulatory Policy, Ministry of Development, Industry, Trade and Services (MDIC), Bras\'ilia, Brazil}
\affil[4]{Faculty of Law of Recife, Federal University of Pernambuco (UFPE), Recife, Brazil}
\date{}
\begin{document}
\maketitle
\thispagestyle{empty}
\begin{center}\small Corresponding author: \href{mailto:maxwell.carvalho@unb.br}{maxwell.carvalho@unb.br}\\[2pt] ORCID: Maxwell Wegelin Sarmento de Carvalho: \href{https://orcid.org/0000-0001-5283-1488}{0000-0001-5283-1488}; Flavio Saab: \href{https://orcid.org/0000-0002-3913-4175}{0000-0002-3913-4175}; Luiz Felipe Monteiro Seixas: \href{https://orcid.org/0000-0001-5714-8952}{0000-0001-5714-8952}; Marne Santos de Melo: \href{https://orcid.org/0000-0001-7617-5390}{0000-0001-7617-5390}\end{center}
\begin{center}\fbox{\parbox{0.9\textwidth}{\small This manuscript has not been peer reviewed. Data, instructions and code:\newline \url{https://doi.org/10.5281/zenodo.24295747}.}}\end{center}
\begin{abstract}
Choosing a language model to evaluate regulatory impact assessments requires deciding which judgment it should reproduce. We compare five models with a human reference across 21 Brazilian reports and 50 criteria; three other judges scored seven of these reports. The models agree with one another more than with the reference. Where the reference gives zero, they give a positive score in about two-thirds of evaluations. The human judges also diverge: the model that agreed most with the reference was the one that agreed least with another judge. The results place the choice and disclosure of the human reference at the center of governing automated evaluation. It falls to the institution to define the interpretation of the criteria it intends to apply and to let it guide the selection, adjustment and monitoring of models.

\end{abstract}

\section{Introduction}

In 2008, reviewing Brazilian regulatory governance, the OECD observed that there was no obligation to conduct regulatory impact assessment (RIA) in the country's decision-making process and recommended making its use mandatory for all executive bodies with regulatory powers (OECD 2008, pp.~62 and 342). Brazil made RIA mandatory through Laws No.~13,848/2019 and No.~13,874/2019 and Decree No.~10,411/2020, with effect from 2021 (Brazil 2019a, 2019b, 2020). State capacity did not keep pace with the law. Between 2015 and 2024, the then eleven federal regulatory agencies lost about 15\% of their workforce and almost 30\% of their spending in real terms, while receiving new procedural obligations, RIA among them (Salinas et al.~2026). The authors treat the case as a warning for the United States debate on downsizing the state: agencies with fewer staff and smaller budgets and the same legal obligations may lose the capacity to meet them.

Saab and Silva (2022) found weaknesses in the impact analysis and the comparison of alternatives of Brazilian RIAs. The reports considered few impacts, used inconsistent comparison methods and drew little on evidence. Regulators relied mainly on their own understanding of the problem, and no report treated uncertainties objectively. Peci et al.~(2026) found lower quality in RIAs prepared with standardized templates. Their interviews show that agencies turned to these templates to comply with legal requirements and speed up the preparation of reports, shifting attention from analysis to formal compliance with the obligation.

The OECD observes that regulators under pressure to do more with less are increasingly turning to artificial intelligence, and lists regulatory impact assessment among the processes it can streamline (OECD 2025a, ch.~5). In a technical note published by the Inter-American Development Bank, López Azumendi et al.~(2026, pp.~3 and 18--20) present these tools as a way to overcome capacity constraints in regulatory improvement in Latin America and the Caribbean and report uses in regulatory impact assessments in Brazil and Australia. Both documents call for human oversight and evaluation of the results. It remains to be asked against which judgment the evaluation is made.

Language models can point out problems in RIAs while they are being prepared or reviewed. Any institution that uses their scores, whether the agency that prepares the RIA or an oversight body that reviews it, has four tasks: to define the position it wants to apply, that is, how the criteria should be interpreted; to make it explicit, saying what it counts as relevant information, how much analysis it expects and how it distinguishes the scores on the scale; to measure the distance between that position and the model it intends to adopt; and to bring the model to that position.

An experienced judge makes these choices on the basis of knowledge that is not always written down. Another judge, human or algorithmic, may interpret the same criteria differently. Making the reference explicit means turning this tacit knowledge into guidelines that others can understand and apply. The institution then has a declared basis for comparing judgments and deciding which differences it accepts.

This article provides the diagnosis: it measures the distance between five models and a reference, tests whether adjustments to the scores reduce it and shows why defining the position and making it explicit come first. Its contribution is to treat the human reference as part of the governance problem. Choosing an expert and an instrument does not say how the instrument was applied, and another expert would apply it differently. Under the hypothesis that the reference changes with the judge, the distance of the model can only be measured in relation to a declared position. Bringing the model to the chosen position is the next stage of the research program.

We use the instrument of Saab and Silva (2022), developed to evaluate the quality of Brazilian RIAs. The reference is the earlier evaluation by one of the instrument's authors. Five language models scored twenty-one RIAs on the fifty criteria, in three runs. Three other human judges scored seven of these reports. This comparison shows the differences between models and the differences between human judges applying the same instrument. The case brings together what the comparison requires: a published instrument, the evaluation by one of its authors of all RIAs from the first period in which RIA was mandatory, and scores from three other human judges.

The models tested agree with one another more than with the reference. They are as close to it as the human judges are to one another; what sets them apart is that they repeat one and the same position, which no institution chose. In the panel of four human judges, replacing the reference judge changes the distance in degree and, in the extreme case, reverses the order of the models. Their scores are higher on forty-eight of the fifty criteria, and the difference varies across criteria. In about two-thirds of the evaluations in which the reference gives zero, the models give a positive score. Adjustments calculated from the mean differences reduce part of this distance in other reports. The results show why institutional use requires knowing how the models behave and making explicit the interpretation they are to reproduce.

\section{Institutional interpretation and algorithmic judgment}

\subsection{Choosing the interpretation to be applied}

An evaluation instrument defines the aspects of the RIA to be examined and the scoring scale. In applying it, the judge decides which information in the report meets each criterion and how much analysis is enough for each score. In the comparison of alternatives, for example, one judge may consider it sufficient that the option of maintaining the current situation is presented. Another may require the report to compare the consequences of that option with those of the others.

Jacobs and Wallach (2021) distinguish the construct to be measured from the information used to measure it. In the case of an RIA, quality is the construct; the information found in the report allows scores to be assigned to the criteria chosen to evaluate it. The link between this information and the score depends on an interpretation of what counts as quality. Two judges can read the same passage and assign different scores because they require different ways of analyzing the problem. Making these requirements explicit shows what lies behind the difference between the scores.

Röttger et al.~(2022) distinguish recording annotators' different interpretations from guiding them to apply a chosen interpretation. The choice depends on the intended use of the data. An institution that intends to use automated evaluations needs to declare how it wants the criteria to be interpreted. This interpretation guides the choice and adjustment of the model, whose scores can then be compared with the reference.

\subsection{From administrative discretion to the tested configuration}

Rules leave choices to those who apply them. Lipsky (1980, pp.~3, 13--14) shows how the decisions of street-level bureaucrats help define the policy that reaches people, within the constraints of rules, organizations and professional norms.

Computerization transfers part of these choices to those who design the systems. Bovens and Zouridis (2002, pp.~181--182) show how the definition of vague terms and the organization of processes come to guide administrative decisions through algorithms and decision trees. With language models, the interpretation of the instructions appears in the evaluations produced and can be examined through them.

Bullock (2019) relates the division of tasks between people and artificial intelligence to complexity, uncertainty and organizational context. Young et al.~(2019) examine artificial discretion as a tool of governance. In the evaluation of RIAs, the criteria of a single instrument require different judgments. Evaluating the comparison of alternatives, for example, requires a different reading from the one used to judge the clarity of the text.

We call a configuration the model, in the version and form of use adopted, with the instructions provided for evaluating the reports. The scores it produces describe its evaluative position: how it applies the criteria and uses the scale. In this study, we measure that position by its distance from a reference.

Zheng et al.~(2023) show that LLM judges favor certain positions in the order of presentation and longer answers. In essay scoring by twelve LLM judges, Sunkavalli (2026) finds a shift in score level in all five version contrasts examined. Mukherjee et al.~(2026) show that agreement among models can coexist with differences from human judgments. Song and Zheng (2026) show that this agreement depends on the evaluation instrument the models receive. On public opinion, Santurkar et al.~(2023) find that the proximity between model responses and human opinions differs across demographic groups. Models tuned with human feedback were closer to groups with a demographic profile similar to that of the annotators; one of them concentrated its responses on the group's most frequent opinion. In summaries of public deliberations, Zhu et al.~(2025) find underrepresentation of minority viewpoints in the summaries of eighteen models.

In public consultation comments, Kim et al.~(2026) kept the text and changed only the identity attributed to its author. The summaries preserved less of the original meaning and used simpler language when the comment was attributed to a street vendor, compared with a financial analyst. The example shows that the identity attributed to the author interferes with the treatment given to the same text.

An institution that adopts a language model without measuring its position does not know what judgment it comes to apply in its name. The more complex and controversial the policy evaluated, the deeper the test needs to go.

\subsection{What to compare}

Three questions organize the comparison. Do the scores repeat, and do the judges agree with one another? How far are they from the chosen reference? What changes in the decision the agency intends to make?

Measurement theory holds that scores vary with the document, the judge, the occasion and the combination of these factors (Cronbach et al.~1972; Brennan 2001). In the comparison with the reference, we examine how much the scores differ on average, where there is disagreement between zero and a positive score, and how the judges rank the reports. Judges can place the reports in the same order and assign different scores to each of them.

To prioritize the review of RIAs with more problems, an agency could start with the reports with the lowest scores. In that case, what matters is whether models and reference produce a similar order. If the decision were to review each aspect of the report that received zero, what would matter is whether the judges assign zero to the same aspects. The comparison should show what changes in the decision the agency intends to make.

Green (2022) assigns to institutions the responsibility to justify the adoption of an algorithm and to show, with evidence, that the proposed human oversight works. In the evaluation of RIAs, this responsibility begins with the interpretation the institution wants to apply and with the model's behavior in applying it.

\section{Design and methods}

Study A compares the scores of four human judges and five configurations on the same seven reports. Study B examines the configurations' evaluations of the twenty-one reports, their repetition across runs and the differences from the reference (Table 1). We also use the seven reports of Study A to calculate adjustments to the scores and check the result on the other fourteen.

\begin{table}[htbp]%
\centering
\caption{Design of the studies.\label{tab1}}%
\begin{tabularx}{\textwidth}{@{}l >{\raggedright\arraybackslash}X >{\raggedright\arraybackslash}X >{\raggedright\arraybackslash}X@{}}
\toprule
\textbf{Component} & \textbf{Reports and judges} & \textbf{Evaluations} & \textbf{Comparison} \\
\midrule
Study A & Seven reports; four human judges and five configurations & One human evaluation and the first run of the models per criterion and report & Agreement among judges and with the reference \\
Study B & Twenty-one reports; reference and five configurations & Three runs of the models; one reference evaluation per criterion and report & Agreement between runs, score differences, use of zero and differences by criterion \\
\bottomrule
\end{tabularx}
\end{table}

\subsection{Corpus and instrument}

The corpus comprises the 21 RIAs collected by Saab and Silva (2022) from the then eleven federal regulatory agencies: all those that accompanied regulatory acts approved between April and December 2021, the first period in which RIA was mandatory. Eight agencies appear because the other three did not approve, in the period, acts accompanied by an RIA under the concepts then in force.

Saab and Silva (2022) built the instrument from the literature on RIA quality and from the documents that guide RIA preparation in Brazil. It comprises fifty criteria in seven dimensions: problem analysis, objectives, identification of alternatives, impact analysis, comparison of alternatives, recommendation and monitoring, and transparency and participation. Several of them correspond to questions in the Reference Checklist for Regulatory Decision-Making annexed to the OECD's 1995 Recommendation, such as the definition of the problem, the comparison of alternatives, the relation between benefits and costs and the opportunity for interested parties to present their views (OECD 1995). Each criterion receives an integer score from zero to five, according to the amount of information and analysis presented. A score of zero corresponds to ``little or no information''; a score of one, to ``superficial information with little analysis and/or documentation''. The six descriptors are in Saab and Silva (2022, Quadro 1).

\subsection{Reference and human panel}

The reference is the set of scores that one of the instrument's authors assigned to the fifty criteria of each of the twenty-one reports, in the evaluation reported in Saab and Silva (2022). Three other judges scored seven reports randomly drawn from this set. All four are coauthors and assigned their scores independently. This panel makes up Study A. The same seven reports are used to calculate the adjustments to the scores, which are then applied to the remaining fourteen. In addition to the main comparison, we use, on the seven reports, each of the other three judges as the reference to check whether the differences found depend on the judge chosen.

\subsection{Models and evaluations}

We tested five models: Claude Opus 4.8, Gemini 3.1 Pro (High), GLM 5.2, GPT-5.5 and Qwen3.5 122B A10B. They cover the three largest laboratories, a non-Western frontier model and an open-weight model, which broadens the diversity of origin among the algorithmic judges. We tested the API, and the result is the same as with the command-line interface for the same model and version. To obtain the same results, the calls use high effort for Claude Opus 4.8, reasoning effort turned off for GPT-5.5 and temperature zero for GLM 5.2 and Qwen3.5; the instructions, the texts and the scores are in the data repository.

Each model received instructions with the same rules, the same fifty criteria, the scale from zero to five and the text extracted from each report. The instructions gave the model the role of evaluating RIAs and set four rules: justify each score only with the text of the report, with a literal excerpt and its location; score only explicit content; use no external knowledge; and, when the text is ambiguous, assign ``the most conservative score'' compatible with it. Each configuration evaluated the reports in three separate runs. There is no neutral instruction, and another wording would define another configuration. We therefore re-evaluated the seven reports of Study A with three models of the panel, Gemini, GLM and Qwen, under two other instructions (section 4.6).

\subsection{Analysis of the scores}

We measure agreement with the quadratically weighted kappa, which gives greater weight to larger differences between scores. On the seven reports scored by all, we calculate the agreement of each pair and the mean of the ten pairs of configurations, the six pairs of human judges and the five pairs of configuration and reference. We use the first run of the models in this comparison. To measure agreement between runs, we compare the three runs of each configuration, pairwise, on the twenty-one reports.

We then compare mean scores and the use of zero. We calculate separately the proportion of positive scores where the reference gave zero and the proportion of zeros where it gave a positive score. For each criterion, we calculate the mean difference from the reference, with the five configurations and the three runs. We also compare the order of the reports using Spearman's correlation, both within each criterion and by the mean of the fifty criteria of each report.

Finally, we test whether adding or subtracting points from the configurations' scores improves their agreement with the reference. For each combination of report and criterion, we use the mean of the fifteen scores produced by the five configurations in the three runs. On the seven reports of Study A, we calculate how far these means were above or below the reference scores. We test three forms of additive correction: a single adjustment for all criteria, one per dimension of the instrument and one per criterion.

We apply these adjustments to the other fourteen reports and check whether agreement with the reference increases. We thus calculate the adjustments on some reports and evaluate their result on the others. To compare the scores on the scale of the instrument, we limit the corrected values to the range from zero to five and round them to integers.

We calculate the 95\% intervals by repeating the analyses on 2,000 samples obtained by drawing reports with replacement. The same report could appear more than once in each sample. We keep together all the evaluations of each report, because the scores of the criteria of the same document are not independent.

\section{Results}

\subsection{The configurations agree with one another more than with the reference}

On the seven reports scored by all, mean agreement among configurations is 0.825, against 0.464 between configurations and reference and 0.435 among human judges (Table 2). Between runs of the same configuration, kappa ranges from 0.888 to 0.961 on the twenty-one reports.

\begin{table}[htbp]%
\centering
\caption{On the common reports, agreement among configurations exceeds their agreement with the reference and agreement among the human judges.\label{tab2}}%
\begin{tabularx}{\textwidth}{@{}>{\raggedright\arraybackslash}X r >{\raggedleft\arraybackslash}p{0.17\textwidth} r@{}}
\toprule
\textbf{Comparison} & \textbf{Pairs} & \textbf{Mean quadratically weighted kappa} & \textbf{95\% interval} \\
\midrule
Configuration--configuration & 10 & 0.825 & 0.793--0.846 \\
Configuration--reference & 5 & 0.464 & 0.321--0.576 \\
Human judge--human judge & 6 & 0.435 & 0.391--0.468 \\
\bottomrule
\end{tabularx}
\begin{tablenotes}
\item[] First run of the models, fifty criteria per report. Percentile intervals from 2,000 resamples of whole reports. The reference judge is part of the human panel.
\end{tablenotes}
\end{table}

The human judges also assign different scores to the same reports. Judge 1 and Judge 2 agree with the reference more than any configuration does, while Judge 3 agrees less than all of them (Figure 1). The distance measured therefore depends on which human judgment is chosen as the reference. With Judges 1 and 2 in that role, the change is one of degree: the mean agreement of the five configurations goes from 0.464, with the reference used, to 0.349 and 0.536, and the order of the configurations is maintained. Judge 3 is the extreme case. Mean agreement with Judge 3 is 0.459, and the order of the configurations is reversed, so that GLM, the closest to the reference used (0.556), is the farthest from Judge 3 (0.390), and Qwen, the farthest from the reference (0.356), is the closest (0.563). A model that reproduced the reference score by score would have with Judge 3 the agreement that the reference has with that judge, 0.188. The configurations are as close to the reference as the human judges are to one another; what sets them apart is the agreement among them.

\begin{figure}[htbp]
\centerline{\includegraphics[width=\textwidth]{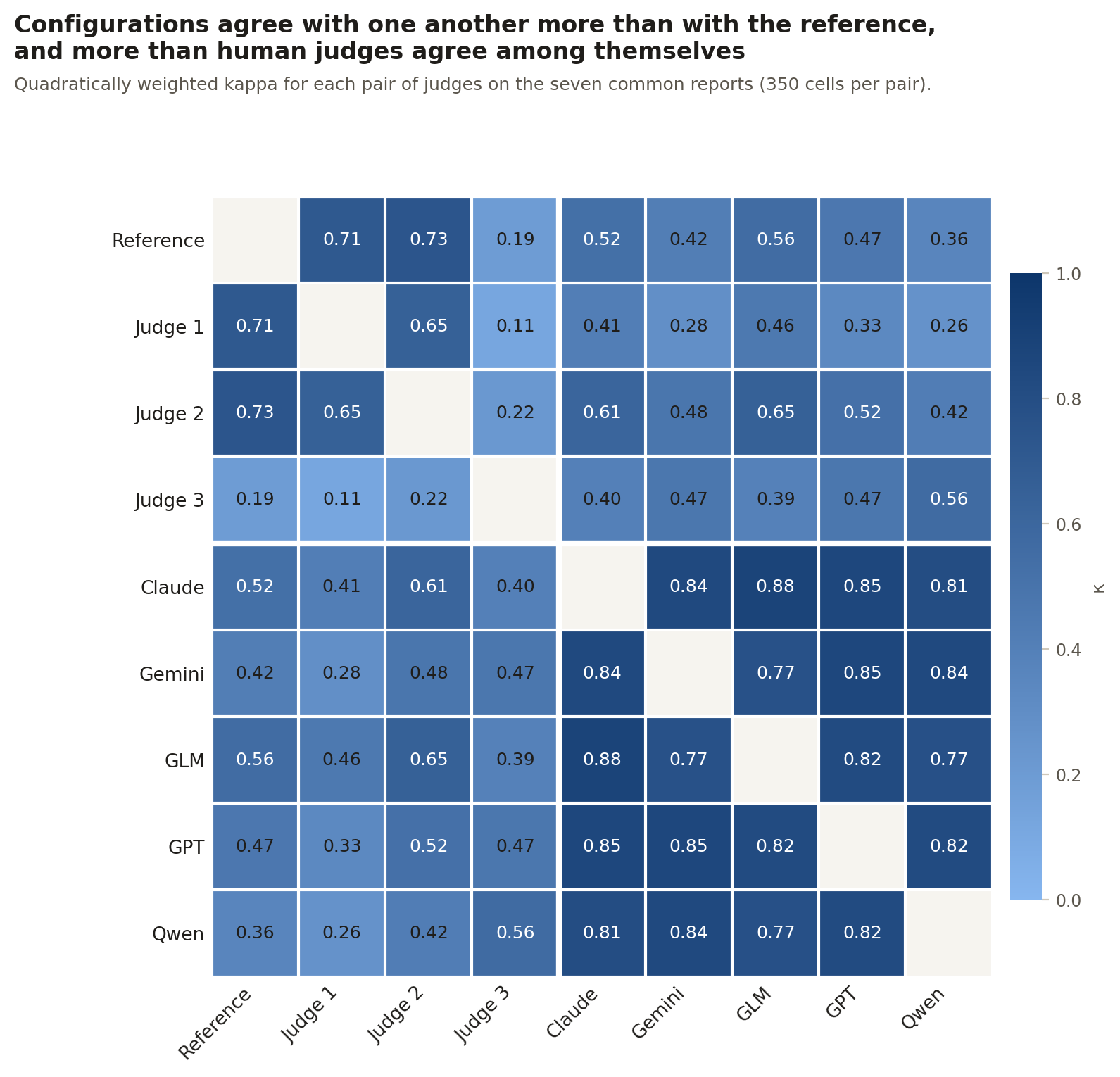}}
\caption{The configurations agree with one another more than with the reference and more than the human judges agree among themselves. Quadratically weighted kappa for each pair of judges on the seven common reports (350 scores per judge); human judges in a single pass, configurations in the first run. Darker cells indicate higher agreement.\label{fig1}}
\end{figure}

\subsection{Higher scores and fewer zeros}

The five configurations give, on average, higher scores than the reference (Table 3). They also use the ends of the scale less: on the seven common reports, 20\% to 51\% of their scores are zero or five, against 41\% to 89\% of the human judges' scores (Figure 2). When the reference gives zero, the configurations often give a positive score. The reverse occurs much less often.

\begin{table}[htbp]%
\centering
\caption{The configurations' means are above the reference mean, and a configuration assigns a positive score when the reference assigns zero more often than the reverse.\label{tab3}}%
\begin{tabularx}{\textwidth}{@{}>{\raggedright\arraybackslash}X r >{\raggedleft\arraybackslash}p{0.17\textwidth} >{\raggedleft\arraybackslash}p{0.17\textwidth}@{}}
\toprule
\textbf{Judge} & \textbf{Mean score} & \textbf{Positive when reference = 0 (n~=~558)} & \textbf{Zero when reference \textgreater{} 0 (n~=~492)} \\
\midrule
Reference & 1.297 & not applicable & not applicable \\
Claude & 2.337 & 71.5\% & 0.2\% \\
Gemini & 2.614 & 52.9\% & 7.9\% \\
GLM & 2.340 & 73.8\% & 1.2\% \\
GPT & 2.521 & 69.9\% & 2.4\% \\
Qwen & 3.022 & 76.5\% & 1.6\% \\
\bottomrule
\end{tabularx}
\begin{tablenotes}
\item[] First run, 1,050 scores per configuration. Zero indicates little or no information.
\end{tablenotes}
\end{table}

\begin{figure}[htbp]
\centerline{\includegraphics[width=\textwidth]{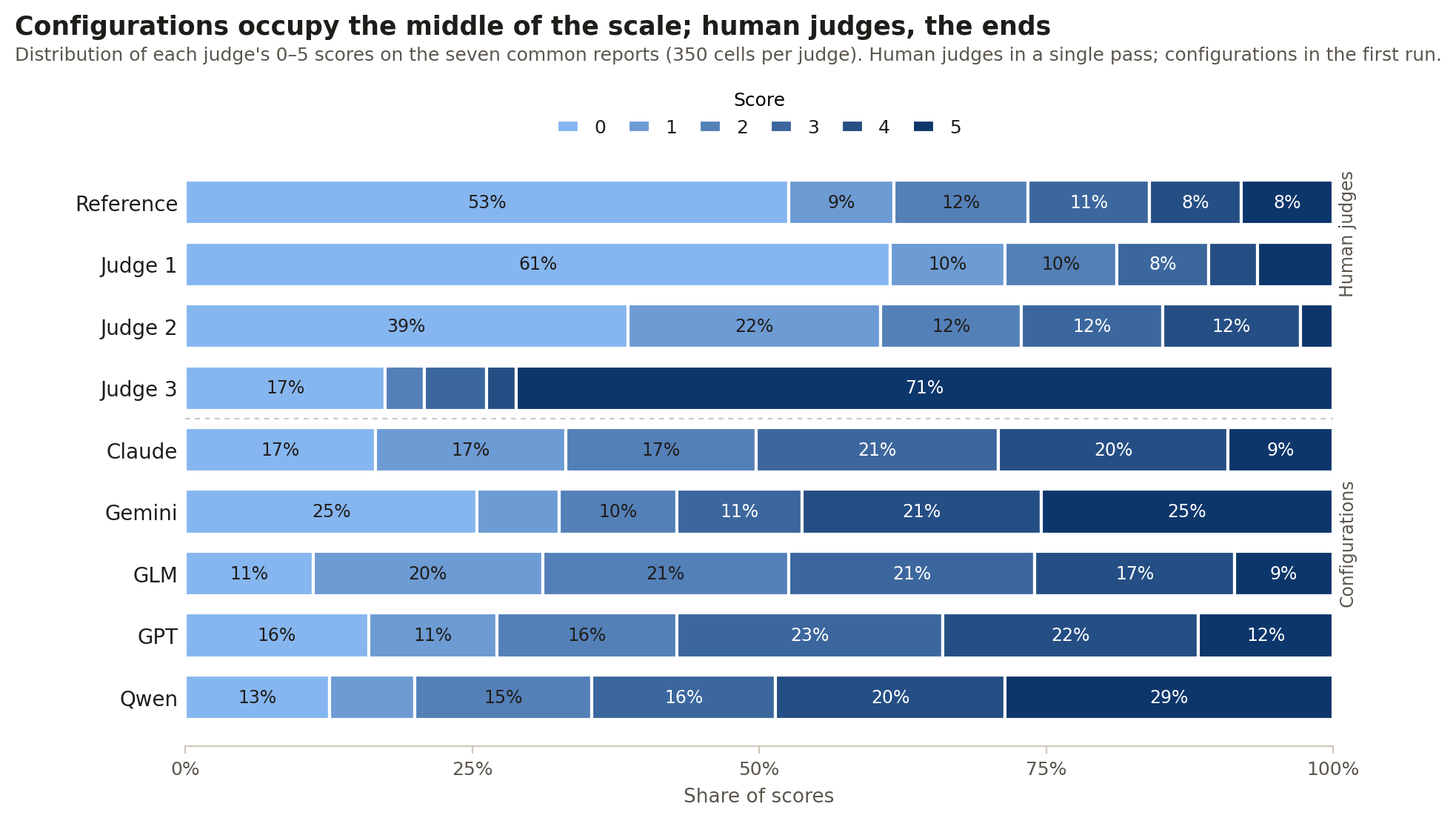}}
\caption{The configurations tend toward the middle of the scale; the human judges, toward the ends. Distribution of scores 0--5 for each judge on the seven common reports (350 scores per judge); human judges in a single pass, configurations in the first run. Labels omitted for segments below 8\%.\label{fig2}}
\end{figure}

Taking the five configurations together, 68.9\% of evaluations are positive where the reference assigns zero (95\% interval, 63.6--73.5\%), and 2.7\% are zero where it assigns a positive score (1.7--4.0\%). In the positive evaluations on reference zeros, the excerpt quoted by the configuration was located in the text of the report in 88.1\% of cases (Table 4).

\begin{table}[htbp]%
\centering
\caption{Textual correspondence of the quotations in zero--positive divergences.\label{tab4}}%
\begin{tabularx}{\textwidth}{@{}>{\raggedright\arraybackslash}X r@{}}
\toprule
\textbf{Measure} & \textbf{Value} \\
\midrule
Zero scores of the reference, out of 1,050 & 558 \\
Positive evaluations by the configurations on reference zeros\textdagger{} & 1,923 \\
--- with the quoted excerpt located in the text of the report\textdaggerdbl{} & 88.1\% \\
--- with the quoted excerpt not located & 4.0\% \\
--- without a quoted excerpt of 25 characters or more & 7.9\% \\
\bottomrule
\end{tabularx}
\begin{tablenotes}
\item[] \textdagger{} Five configurations, first run, 21 reports. \textdaggerdbl{} Segments of at least 25 characters of the quotation found in the normalized text or by partial similarity of 90 or more; when both reference and configuration score above zero, the rate is 93.7\%.
\end{tablenotes}
\end{table}

In the use of zero, the difference holds when another human judge provides the reference. On the seven common reports, with each of the other three judges in that role, the configurations give a positive score over a zero in 46\% to 75\% of evaluations and a zero over a positive score in 2\% to 8\%. Even in the forty-eight cases in which the four human judges assign zero, 35\% of the configurations' evaluations are positive. The human judges also differ among themselves in the use of zero: one of them gives a positive score to 13\% of the reference's zero scores, and another, to 68\%. In the mean score, the difference changes sign with Judge 3. The configurations are 1.2 to 1.6 points above the reference and Judges 1 and 2 and 1.3 points below Judge 3.

\subsection{Divergence varies across criteria}

The configurations give higher scores than the reference on forty-eight of the fifty criteria, taking the mean of the five configurations across the three runs and the twenty-one reports (Figure 3). The largest difference appears in C31, which assesses the do-nothing alternative as the baseline: 3.20 points above the reference. On this criterion, the reference gives zero to eighteen of the twenty-one reports. The differences by criterion are similar in the two sets of reports, with a correlation of 0.880 between those estimated on the seven and on the remaining fourteen.

\begin{figure}[htbp]
\centerline{\includegraphics[width=\textwidth]{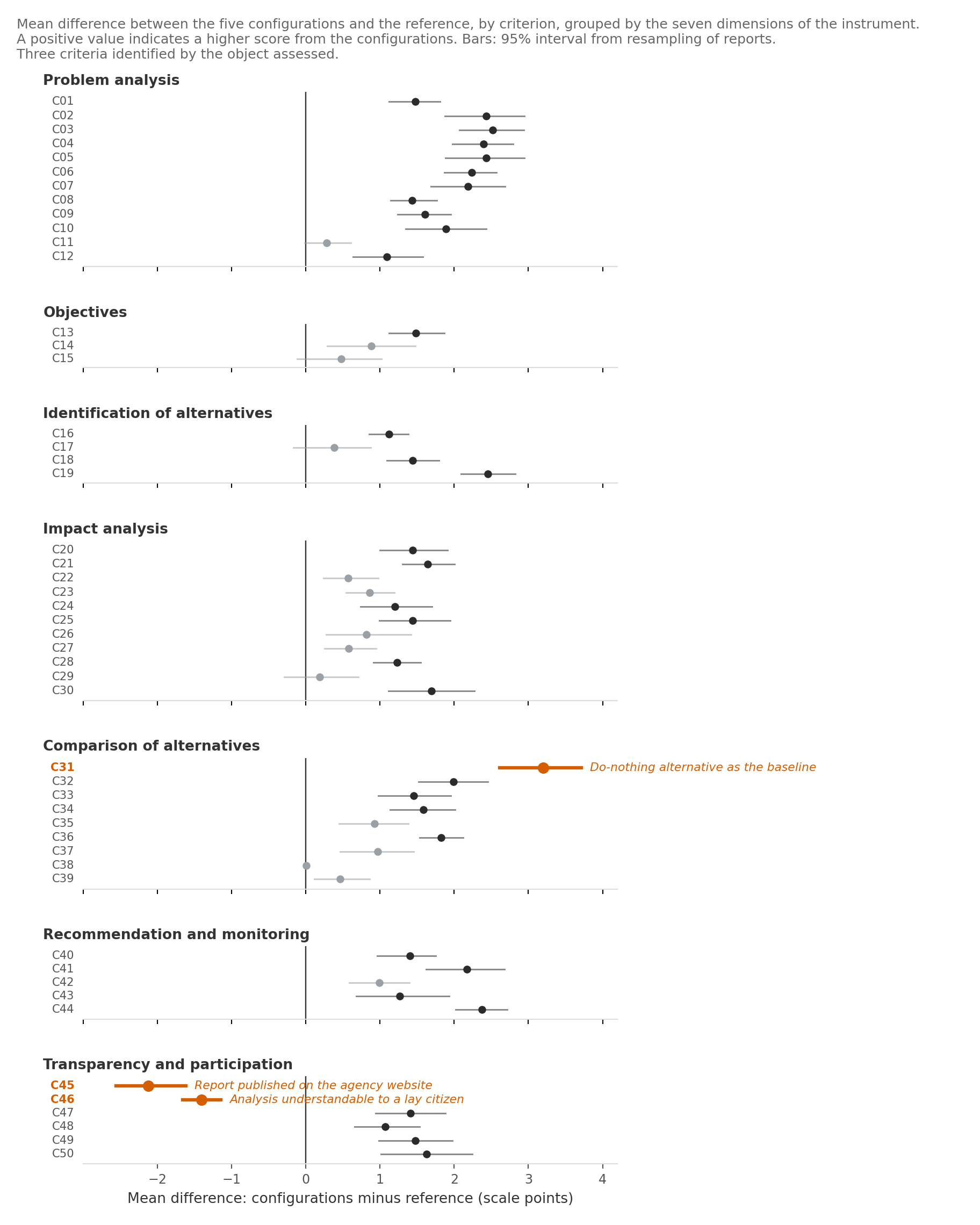}}
\caption{Divergence varies across criteria, and the two with a mean score below the reference are in the transparency and participation dimension.\label{fig3}}
\end{figure}

In the ANEEL 8 report (RIA Report No.~0002/2021, pp.~14--15), the do-nothing alternative maintains the current stages and deadlines and takes part in the comparison of advantages and disadvantages. On C31, the reference gives zero. In the first run, Claude, Gemini, GPT and Qwen give five, and GLM gives four, justifying the scores by the use of the current regulation as the line of comparison. The same report thus receives scores from zero to five. The descriptor ``little or no information'' does not clarify what was missing for the reference to assign a positive score.

In the ANA 16 report (Report No.~1/2020/CORSH/SOE, pp.~24--25, 33 and 36), the do-nothing alternative describes the current conditions of the reservoirs and is compared with the adoption of new conditions. The reference gives two, while Claude, Gemini, GPT and Qwen give five, and GLM gives four in the first run. The scale distinguishes little analysis, at score two, from the analysis of many aspects, at score four, or of all or almost all, at score five. It does not identify which aspects of this comparison would justify each score. The two cases remain without arbitration, and that is the result. From the instrument alone, there is no way of knowing why the scores differ. On the criteria that require more inference, either the instrument is specified in more detail, or the only form of arbitration is to ask whoever gave the score, and the answer changes from judge to judge.

\subsection{How far the adjustments bring the scores toward the reference}

Adding or subtracting points from the scores brings the configurations' evaluations closer to the reference. On the fourteen reports reserved for evaluating the adjustments, kappa goes from 0.463 to 0.589 with a single adjustment, 0.625 with one per dimension and 0.773 with one per criterion (Table 5). In the last case, the increase is 0.310, with a 95\% interval from 0.258 to 0.359.

\begin{table}[htbp]%
\centering
\caption{Agreement with the reference before and after the adjustments.\label{tab5}}%
\begin{tabularx}{\textwidth}{@{}>{\raggedright\arraybackslash}X >{\raggedleft\arraybackslash}p{0.17\textwidth}@{}}
\toprule
\textbf{Adjustment calculated on the seven reports of Study A} & \textbf{Weighted kappa with the reference on the other fourteen} \\
\midrule
None & 0.463 \\
Single, for all criteria & 0.589 \\
Per dimension & 0.625 \\
Per criterion & 0.773 \\
\bottomrule
\end{tabularx}
\begin{tablenotes}
\item[] Mean of the configurations' fifteen scores for each combination of report and criterion. All comparisons use the same 700 scores, limited to the range from zero to five and rounded to integers.
\end{tablenotes}
\end{table}

We also made a simple comparison: we calculated the reference's mean score on each criterion in the seven reports and assigned that score to the remaining fourteen. This procedure reaches a kappa of 0.644. It gives the same score to all reports within each criterion. Part of the agreement can therefore be obtained merely by reproducing the criterion means.

When the mean of the fifteen scores is adjusted per criterion, the proportion of positive scores where the reference gives zero falls from 73.8\% to 34.5\%. In the opposite direction, the proportion of zeros where the reference gives a positive score rises from 0.3\% to 5.5\%. The adjustment brings the scores closer and changes the use of zero. Because it adds or subtracts the same value for all the reports on a criterion, it does not bring their order closer to the order of the reference: within each criterion, the mean correlation is 0.507 (Spearman).

\subsection{The differences change what would be reviewed}

An agency can use the scores to identify points of an RIA that need review. Under the hypothetical rule of Table 6, every zero score would send the assessed aspect for review. Replacing the reference with a configuration would change this referral in 32\% to 41\% of evaluations, mainly by removing points from review. In a scenario in which the reference is replaced by another human judge, 23\% to 37\% of referrals would change on the seven reports of the panel; with a configuration in its place, 33\% to 42\%.

Another possible use is to give priority to reviewing the reports with the lowest mean scores. To examine this use, we calculated the mean of the fifty criteria of each report and compared the rankings produced by the configurations and by the reference. The correlations range from 0.670 to 0.777. The results show that closeness in the ranking of reports can coexist with differences in the points indicated for review.

A third use is the overall diagnosis. Saab and Silva (2022) found weaknesses mainly in impact analysis and in the comparison of alternatives, and these are the two dimensions with the lowest mean score for the reference and for each of the five configurations. Across the fifty criteria, Spearman's correlation between the reference means and the configuration means is 0.762. The conclusions by criterion change. Saab and Silva (2022) record that no RIA treated uncertainties about the problem objectively; on this criterion, the reference gives zero to all twenty-one reports, and the configurations give a positive score in 77.5\% of evaluations. Transparency and participation is the dimension with the highest score for the reference and the third lowest for the configurations.

\begin{table}[htbp]%
\centering
\caption{Changes in referral under a hypothetical rule for zeros and correlation between the rankings of reports.\label{tab6}}%
\begin{tabularx}{\textwidth}{@{}>{\raggedright\arraybackslash}X >{\raggedleft\arraybackslash}p{0.17\textwidth} >{\raggedleft\arraybackslash}p{0.17\textwidth}@{}}
\toprule
\textbf{Configuration} & \textbf{Evaluations whose referral would change\textdagger{}} & \textbf{Correlation between the rankings of reports\textdaggerdbl{}} \\
\midrule
Claude & 400 (38\%) & 0.777 \\
Gemini & 334 (32\%) & 0.670 \\
GLM & 418 (40\%) & 0.764 \\
GPT & 402 (38\%) & 0.753 \\
Qwen & 435 (41\%) & 0.761 \\
\bottomrule
\end{tabularx}
\begin{tablenotes}
\item[] First run, 21 reports, 1,050 scores; the reference assigns zero to 558. \textdagger{} Rule: every zero score goes to review; counts the scores that the reference would refer and the configuration would not, and the reverse. \textdaggerdbl{} Spearman between the per-report means of the configuration and of the reference.
\end{tablenotes}
\end{table}

\subsection{Another instruction changes the scores and does not bring them closer to the reference}

We re-evaluated the seven reports of Study A with three models of the panel, Gemini, GLM and Qwen, under three conditions: the panel's instructions; the same rules written in other words and with the criteria in another order; and an instruction that asks for expert judgment, allows the use of knowledge about the subject and makes the literal excerpt optional. Rewriting the rules and changing the order of the criteria changes the mean score by up to 0.12 points. Asking for expert judgment raises the mean score of the three models, by 0.19 to 0.39 points, and reduces agreement with the reference. Across the nine combinations of model and instruction, this agreement lies between 0.298 and 0.492, below the agreement that Judges 1 and 2 have with the reference. The three models continue to agree with one another (0.810 to 0.884). The instruction moves the model's position, and none of the three brought it to the reference.

\section{Discussion}

\subsection{The institution needs to define its position before adopting a model}

The models' position exists and repeats. The scores of each configuration agree across runs, the configurations agree with one another (0.825), and the differences by criterion are similar in the two sets of reports. Even where the four human judges give zero, 35\% of the configurations' evaluations are positive. The instructions told the model, when the text is ambiguous, to assign the most conservative score, and the scores were above those of the reference. Another instruction shifts the scores without bringing them to the reference.

The human judges also differ among themselves. The instrument is the same, and its application produces different judgments. Under the hypothesis that the human reference changes from one judge to another, the distance measures the relation between two positions, and neither of them is given in advance. Most of the time, we expect the difference between human references to be one of degree. That was the case with Judges 1 and 2: the mean agreement of the configurations ranges from 0.349 to 0.536, and the order among them is maintained. Judge 3 is the extreme case, in which the order of the configurations is reversed and they give lower scores than the human judge. In both scenarios there is more reason to measure the distance, because a model that reproduced the reference used score by score would have an agreement of 0.188 with Judge 3. The configurations are as close to the reference (0.464) as the human judges are to one another (0.435); what sets them apart is that they repeat one and the same position, which no institution chose.

The distance measured here has two sources, the position of the models and a human reference that has not yet been made explicit. Hence the tasks of any institution that evaluates RIAs with models. The first is to define the position it wants to apply. The second is to make it explicit, so that other judges, human or algorithmic, can follow it and so that evaluations can be compared with it. The third is to measure the distance between that position and the configuration it intends to adopt, as we did here with a reference. The fourth is to bring the configuration to that position.

Bovens and Zouridis (2002) show how computerization transfers part of discretion to the design of systems. In evaluation by language models, the institution also makes choices when it defines the instructions and the conditions of evaluation. Yeung (2018, p.~505) distinguishes three stages in algorithmic regulation, which are standard setting, information gathering and monitoring, and sanction and behavioral change. In the evaluation of RIAs by models, defining the position and making it explicit corresponds to the first; measuring the distance and monitoring the scores, to the second; bringing the configuration to that position, to the third. In essay scoring, the models' position changed from one version to another (Sunkavalli 2026); monitoring therefore continues after adoption.

\subsection{What the scale used leaves open}

Zero covers both little information and no information. The score alone does not reveal which of these situations led to the judgment or what the judge considered sufficient to score above zero. That is why the reference needs to come with an explanation of how it was applied. Ellig et al.~(2013, sec.~3), evaluating United States regulatory analyses with the zero-to-five scale that Saab and Silva (2022) adapted, trained the judges, wrote guidelines with examples of what would justify each score and had two judges score each analysis and discuss the differences until they reached consensus. Before that discussion, agreement between them was moderate, with a kappa of 0.45. In the coding of Fritsch et al.~(2017, p.~328), on British impact assessments, each item was marked as present or absent. Here, the scale also asks the judge to assess how far the information was analyzed. Turning this tacit knowledge into explicit guidelines will be a task for the second stage of the program.

The adjustments give the measure of the problem: part of the distance is a constant difference, which an adjustment removes; the other part changes from report to report. Explaining why the judges assigned different scores to the same report requires clarifying the interpretations each of them used.

\subsection{Cautions in using models to evaluate public policies}

The results add to what is already known about these models. They favor certain positions in the order of presentation and longer answers (Zheng et al.~2023), treat the same text differently according to the identity attributed to its author (Kim et al.~2026), underrepresent minority viewpoints when summarizing deliberations (Zhu et al.~2025) and can concentrate responses on the most frequent opinion (Santurkar et al.~2023). In choosing a hotel or a travel itinerary, these deviations cost little. In the evaluation of a public policy, the cost is the loss of minority positions and the convergence of judgments toward the middle.

The caution also applies to the reference. In United States securities enforcement, algorithms trained on data from the agency's own enforcement actions reflect the assumptions and biases of the staff who conducted them (OECD 2025b, ch.~4).

The human judges in this study were chosen for their technical knowledge and experience in regulatory quality, and even so their scores diverge. In the United States, the quality of regulatory analyses varied with the proximity between the agency and each administration's priorities (Ellig et al.~2013). The question of who judges remains open: at what moments and in which dimensions of the RIA a government's political orientation or an economic doctrine reaches the scores, and how far the agencies' technical staff remain insulated from them. A panel deliberately composed of judges with different backgrounds and different economic and political positions would measure how much the human reference moves in such cases. The models tested concentrate their scores in the middle of the scale. In more controversial policies, in which human positions are farther apart, this tendency is likely to move them even farther from any human position taken as the reference.

\subsection{Parallels in the analysis of regulatory texts}

The automated analysis of regulatory texts offers a parallel. In European Union laws, Franchino et al.~(2024, pp.~699--700) identify more constraints on the bureaucracy with their model than with hand-coding. The authors suggest that the difference stems mainly from the coder recognizing certain sentences as constraints only when they are followed by detailed rules. In the same comparison, another automated procedure correlates more highly with this model than with hand-coding.

Senninger and Blom-Hansen (2021, p.~1443) show how interpretive decisions enter the classification of the opinions of the Regulatory Scrutiny Board, the body that reviews the European Commission's impact assessments. In their examples, asking the report to consider more alternatives is a major change request; a generic request to describe the preferred option in more detail falls outside that category. In both studies, hand-coding incorporates choices about how to interpret the content of the documents. In automated evaluation, deciding which interpretation the model should reproduce becomes part of the governance of the procedure. This study shows, with scores from human judges and from models for the same seven reports, that the distance measured depends on that decision.

The relation between text and judgment needs to be examined in each task. In summaries of hydropower relicensing meetings, the automated procedure of Scott et al.~(2020, p.~225) finds more attendance and fewer actions than hand-coding; the authors attribute these differences to the reading of context. In pandemic legal measures, the coders in Egger et al.~(2024, p.~718) reported automated results that were much more reliable for closures than for the extension of executive powers, which required careful reading.

Saab and Silva (2023) show difficulties in turning knowledge about RIA into practice, and Peci et al.~(2026) distinguish analytical guidance from filling in templates. In evaluation, the problem appears when the criteria leave to the judge decisions about how to recognize and judge the analysis presented. The disagreements in this study indicate where these decisions need to be explained so that other judges can apply the same interpretation.

\subsection{Limitations}

The reference is the judgment of one judge, and the four human judges are coauthors. The human panel covers seven reports. The corpus comprises twenty-one RIAs from one country, from the first period in which RIA was mandatory. Each model was evaluated in one version and with one set of instructions; the test with other instructions covers three models and seven reports. The adjustments were calculated on a single split of the reports.

\subsection{The next stage}

The next stage of the program starts from the disagreements measured here. It will make the reference explicit, clarifying how the judges relate the content of the reports to the scores, and test which changes in the instructions and in the information available bring the configurations closer to it. Comparison on other documents will show whether these guidelines help human judges and models apply the chosen interpretation.

\section{Conclusion}

The choice of the human reference is part of the governance of automated evaluation. In this study, the models agreed with one another more than with the reference adopted, while the human judges also diverged when applying the same instrument. Replacing the reference judge went as far as reversing the comparison: the model that agreed most with one judge was the one that agreed least with another. Choosing the reference therefore changes which model appears closest to the desired judgment.

The adjustments tested reduced part of the distance in reports that did not take part in their calculation. The cases of the do-nothing alternative show another task: explaining what each judge considered sufficient analysis to assign a score. The same report, evaluated under the same criterion, received different scores. Making explicit the knowledge used in these decisions gives the institution a basis for choosing the interpretation it wants to apply.

For the institution, the decisive step is to establish how the criteria should be interpreted and to use that reference to choose, adjust and monitor the models. By automating evaluation, it extends the reach of a judgment. It falls to the institution to define and make explicit which judgment will be applied in its name.

\section*{Declarations}
\paragraph{Data availability.} The data, the instructions and the code that support the findings of this study are openly available in Zenodo at \url{https://doi.org/10.5281/zenodo.24295747}.

\paragraph{Funding.} No specific funding, grants or AI credits were received for this study.

\paragraph{Competing interests.} Flavio Saab co-developed the instrument and supplied the expert reference. Luiz Felipe Monteiro Seixas, Henrique Cavalieri da Silva and Marne Santos de Melo supplied the additional human judgments. All are coauthors. Three panel members work at MDIC; Flavio Saab is Director of Regulatory Quality. Scores were originally assigned individually, without consulting Flavio Saab's scores or discussing responses before delivery. Shared professional and academic contexts remain relevant design limitations. No professional or financial relationships with the model suppliers, or additional interests beyond the stated affiliations, were reported.

\paragraph{Author contributions.} Maxwell Wegelin Sarmento de Carvalho and Flavio Saab, conceptualization and methodology; Maxwell Wegelin Sarmento de Carvalho, formal analysis, data curation, visualization and original draft; Maxwell Wegelin Sarmento de Carvalho, Flavio Saab and Luiz Felipe Monteiro Seixas, validation and review/editing; all authors, investigation.

\paragraph{Use of artificial intelligence.} The authors used Claude and Codex to assist with drafting, translation, critical reading, programming and checking analyses. These editorial and analytical uses are distinct from the configurations evaluated as judges. The authors remain responsible for the text, sources, analytical decisions and final verification.

\paragraph{Institutional position.} The expert interpretation is proposed as a possible institutional target; the study does not record adoption by ANEEL, MDIC or another agency. The manuscript does not present the authors' judgments as an official institutional position.

\section*{References}
{\small
\noindent\hangindent=1.5em Bovens, M. \& Zouridis, S. (2002). From street-level to system-level bureaucracies: how information and communication technology is transforming administrative discretion and constitutional control. \emph{Public Administration Review}, 62(2), 174--184. \url{https://doi.org/10.1111/0033-3352.00168}

\noindent\hangindent=1.5em Brazil (2019a). Lei n\textordmasculine{} 13.848, de 25 de junho de 2019. Dispõe sobre a gestão, a organização, o processo decisório e o controle social das agências reguladoras. \emph{Diário Oficial da União}. \url{https://www.planalto.gov.br/ccivil_03/_ato2019-2022/2019/lei/l13848.htm}

\noindent\hangindent=1.5em Brazil (2019b). Lei n\textordmasculine{} 13.874, de 20 de setembro de 2019. Institui a Declaração de Direitos de Liberdade Econômica. \emph{Diário Oficial da União}. \url{https://www.planalto.gov.br/ccivil_03/_ato2019-2022/2019/lei/l13874.htm}

\noindent\hangindent=1.5em Brazil (2020). Decreto n\textordmasculine{} 10.411, de 30 de junho de 2020. Regulamenta a análise de impacto regulatório, de que tratam o art. 5\textordmasculine{} da Lei n\textordmasculine{} 13.874, de 20 de setembro de 2019, e o art. 6\textordmasculine{} da Lei n\textordmasculine{} 13.848, de 25 de junho de 2019. \emph{Diário Oficial da União}. \url{https://www.planalto.gov.br/ccivil_03/_ato2019-2022/2020/decreto/d10411.htm}

\noindent\hangindent=1.5em Brennan, R. L. (2001). \emph{Generalizability Theory}. New York: Springer.

\noindent\hangindent=1.5em Bullock, J. B. (2019). Artificial intelligence, discretion, and bureaucracy. \emph{American Review of Public Administration}, 49(7), 751--761. \url{https://doi.org/10.1177/0275074019856123}

\noindent\hangindent=1.5em Cronbach, L. J., Gleser, G. C., Nanda, H. \& Rajaratnam, N. (1972). \emph{The Dependability of Behavioral Measurements: Theory of Generalizability for Scores and Profiles}. New York: Wiley.

\noindent\hangindent=1.5em Egger, C., Caselli, T., Tziafas, G., de Saint Phalle, E. \& de Vries, W. (2024). Extracting and classifying exceptional COVID-19 measures from multilingual legal texts: the merits and limitations of automated approaches. \emph{Regulation \& Governance}, 18(3), 704--723. \url{https://doi.org/10.1111/rego.12557}

\noindent\hangindent=1.5em Ellig, J., McLaughlin, P. A. \& Morrall, J. F. III (2013). Continuity, change, and priorities: the quality and use of regulatory analysis across US administrations. \emph{Regulation \& Governance}, 7(2), 153--173. \url{https://doi.org/10.1111/j.1748-5991.2012.01149.x}

\noindent\hangindent=1.5em Franchino, F., Migliorati, M., Pagano, G. \& Vignoli, V. (2024). Concepts and measures of bureaucratic constraints in European Union laws from hand-coding to machine-learning. \emph{Regulation \& Governance}, 18(3), 688--703. \url{https://doi.org/10.1111/rego.12543}

\noindent\hangindent=1.5em Fritsch, O., Kamkhaji, J. C. \& Radaelli, C. M. (2017). Explaining the content of impact assessment in the United Kingdom: learning across time, sectors, and departments. \emph{Regulation \& Governance}, 11(4), 325--342. \url{https://doi.org/10.1111/rego.12129}

\noindent\hangindent=1.5em Green, B. (2022). The flaws of policies requiring human oversight of government algorithms. \emph{Computer Law \& Security Review}, 45, 105681. \url{https://doi.org/10.1016/j.clsr.2022.105681}

\noindent\hangindent=1.5em Jacobs, A. Z. \& Wallach, H. (2021). Measurement and fairness. In \emph{Proceedings of the 2021 ACM Conference on Fairness, Accountability, and Transparency}, 375--385. \url{https://doi.org/10.1145/3442188.3445901}

\noindent\hangindent=1.5em Kim, S., Janssen, M. A., Wang, J., Min-Venditti, A., Karanjia, N. \& Anderies, J. M. (2026). All public voices are equal, but are some more equal than others to LLMs? arXiv:2604.17247.

\noindent\hangindent=1.5em Lipsky, M. (1980). \emph{Street-Level Bureaucracy: Dilemmas of the Individual in Public Services}. New York: Russell Sage Foundation.

\noindent\hangindent=1.5em López Azumendi, S., Cáceres, C. \& Guio, A. (2026). \emph{Inteligência artificial para uma melhor regulação: oportunidades e desafios para a América Latina e o Caribe}. Technical note. Inter-American Development Bank.

\noindent\hangindent=1.5em Mukherjee, S., Abid, H., Bali, K. \& Sitaram, S. (2026). The geometry of LLM-as-judge: why inter-LLM consensus is not human alignment. In \emph{Findings of the Association for Computational Linguistics: EMNLP 2026}, 36237--36266. \url{https://aclanthology.org/2026.findings-emnlp.1696/}

\noindent\hangindent=1.5em OECD (1995). \emph{Recommendation of the Council on Improving the Quality of Government Regulation}, C(95)21/FINAL, OECD/LEGAL/0278. Paris: OECD. \url{https://legalinstruments.oecd.org/en/instruments/OECD-LEGAL-0278}

\noindent\hangindent=1.5em OECD (2008). \emph{Relatório sobre a Reforma Regulatória. Brasil: fortalecendo a governança para o crescimento}. Brasília: Presidência da República. \url{https://www.gov.br/casacivil/pt-br/.arquivos/ocde_portugues.pdf}

\noindent\hangindent=1.5em OECD (2025a). \emph{Governing with Artificial Intelligence: The State of Play and Way Forward in Core Government Functions}. Paris: OECD Publishing. \url{https://www.oecd.org/en/publications/governing-with-artificial-intelligence_795de142-en.html}

\noindent\hangindent=1.5em OECD (2025b). \emph{OECD Regulatory Policy Outlook 2025}. Paris: OECD Publishing. \url{https://www.oecd.org/en/publications/oecd-regulatory-policy-outlook-2025_56b60e39-en/full-report/regulating-for-the-future_e948d334.html}

\noindent\hangindent=1.5em Peci, A., Pilla, L. H. L. de, Saab, F., Viana, L. B. F. \& Trigo, S. A. (2026). ``Hitting the target, but missing the point'' in regulatory impact assessments: does bureaucratization lead to better RIAs? \emph{Regulation \& Governance}. \url{https://doi.org/10.1111/rego.70166}

\noindent\hangindent=1.5em Röttger, P., Vidgen, B., Hovy, D. \& Pierrehumbert, J. B. (2022). Two contrasting data annotation paradigms for subjective NLP tasks. In \emph{Proceedings of the 2022 Conference of the North American Chapter of the Association for Computational Linguistics: Human Language Technologies}, 175--190. \url{https://aclanthology.org/2022.naacl-main.13/}

\noindent\hangindent=1.5em Saab, F. \& Silva, S. A. M. (2022). Qual a qualidade da análise de impacto regulatório elaborada por agências reguladoras do Brasil? \emph{Revista de Administração Pública}, 56(4), 529--549. \url{https://doi.org/10.1590/0034-761220220111}

\noindent\hangindent=1.5em Saab, F. \& Silva, S. A. M. (2023). Influence factors on the quality of regulatory impact analysis in Brazil. \emph{Impact Assessment and Project Appraisal}, 41(6), 476--488. \url{https://doi.org/10.1080/14615517.2023.2268996}

\noindent\hangindent=1.5em Salinas, N., Assumpção, C., Thevenard, L. \& Ribeiro, J. S. (2026). Can regulators do more with less? Brazil's federal agencies under budget and workforce pressure. Commentary, 25 March. Washington, DC: George Washington University Regulatory Studies Center. \url{https://regulatorystudies.columbian.gwu.edu/can-regulators-do-more-less-brazils-federal-agencies-under-budget-and-workforce-pressure}

\noindent\hangindent=1.5em Santurkar, S., Durmus, E., Ladhak, F., Lee, C., Liang, P. \& Hashimoto, T. (2023). Whose opinions do language models reflect? arXiv:2303.17548.

\noindent\hangindent=1.5em Scott, T. A., Ulibarri, N. \& Scott, R. P. (2020). Stakeholder involvement in collaborative regulatory processes: using automated coding to track attendance and actions. \emph{Regulation \& Governance}, 14(2), 219--237. \url{https://doi.org/10.1111/rego.12199}

\noindent\hangindent=1.5em Senninger, R. \& Blom-Hansen, J. (2021). Meet the critics: analyzing the EU Commission's Regulatory Scrutiny Board through quantitative text analysis. \emph{Regulation \& Governance}, 15(4), 1436--1453. \url{https://doi.org/10.1111/rego.12312}

\noindent\hangindent=1.5em Song, M. \& Zheng, M. (2026). Beyond the illusion of consensus: from surface heuristics to knowledge-grounded evaluation in LLM-as-a-judge. In \emph{Proceedings of the 2026 Conference on Empirical Methods in Natural Language Processing}, 35416--35433. \url{https://aclanthology.org/2026.emnlp-main.1552/}

\noindent\hangindent=1.5em Sunkavalli, V. K. (2026). LLM judges as raters: a pre-registered audit of severity, halo, reliability, and version instability in LLM essay scoring on public corpora. arXiv:2608.29517.

\noindent\hangindent=1.5em Yeung, K. (2018). Algorithmic regulation: a critical interrogation. \emph{Regulation \& Governance}, 12, 505--523. \url{https://doi.org/10.1111/rego.12158}

\noindent\hangindent=1.5em Young, M. M., Bullock, J. B. \& Lecy, J. D. (2019). Artificial discretion as a tool of governance: a framework for understanding the impact of artificial intelligence on public administration. \emph{Perspectives on Public Management and Governance}, 2(4), 301--313. \url{https://doi.org/10.1093/ppmgov/gvz014}

\noindent\hangindent=1.5em Zheng, L., Chiang, W.-L., Sheng, Y., Zhuang, S., Wu, Z., Zhuang, Y., Lin, Z., Li, Z., Li, D., Xing, E. P., Zhang, H., Gonzalez, J. E. \& Stoica, I. (2023). Judging LLM-as-a-judge with MT-Bench and Chatbot Arena. In \emph{NeurIPS 2023 Datasets and Benchmarks Track}. arXiv:2306.05685.

\noindent\hangindent=1.5em Zhu, S., Yang, S., Bakker, M. A., Pentland, A. \& Pei, J. (2025). Can AI truly represent your voice in deliberations? A comprehensive study of large-scale opinion aggregation with LLMs. arXiv:2510.05154.
}
\end{document}